\documentclass[letterpaper, 10 pt, conference]{ieeeconf}  
\IEEEoverridecommandlockouts   
\usepackage[T1]{fontenc}
\usepackage[utf8]{inputenc}
\usepackage{times}             
\usepackage{amsmath,amssymb}
\usepackage{graphicx}
\graphicspath{{figures/}}
\usepackage{booktabs}
\usepackage{multirow}
\usepackage{xcolor}
\usepackage{colortbl}   
\usepackage{tabularx}
\usepackage[commandnameprefix=ifneeded, commentmarkup=margin]{changes}
\definechangesauthor[name={Sangwoo}, color=blue]{SY}

\usepackage{xspace}
\usepackage{subcaption}        
\usepackage{cite}              
\usepackage[hidelinks]{hyperref}
\usepackage[capitalise,noabbrev]{cleveref}   

\crefname{figure}{Fig.}{Figs.}
\Crefname{figure}{Fig.}{Figs.}
\crefname{table}{Table}{Tables}
\crefname{section}{Section}{Sections}
\crefname{subsection}{Section}{Sections}
\crefname{equation}{}{}
\creflabelformat{equation}{(#2#1#3)}

\newcommand{\method}{EgoArt\xspace}                
\newcommand{\sfd}{SceneFun3D\xspace}
\newcommand{\hoi}{HOI4D\xspace}
\newcommand{\epic}{EPIC-KITCHENS\xspace}
\newcommand{\arctic}{ARCTIC\xspace}
\newcommand{\ma}{MA\xspace}                            
\newcommand{\pdet}{PDet\xspace}
\newcommand{\miou}{mIoU\xspace}

\newcommand{\ie}{i.e.,\xspace}
\newcommand{\eg}{e.g.,\xspace}
\newcommand{\axis}{\mathbf{n}}
\newcommand{\origin}{\mathbf{q}}
\newcommand{\sweep}{L}
\newcommand{\best}[1]{\textbf{#1}}
\newcommand{\second}[1]{\underline{#1}}   

\newcommand{\placeholderfig}[3]{
  \IfFileExists{figures/#1}{\includegraphics[width=#2]{#1}}%
  {\framebox{\parbox[c][0.12\textwidth][c]{\dimexpr#2-2\fboxsep-2\fboxrule\relax}{\centering\color{red}\small
     TODO figure: \texttt{figures/#1}\par #3}}}}

\title{\LARGE \bf EgoArt: Learning 3D Articulation Affordances \\ from Egocentric Human Interaction Videos%
}

\author{Andrew Sangwoo Ye$^{1}$, Jiaqi Chen$^{1}$, Marc Pollefeys$^{1}$ and Taein Kwon$^{2,*}$
\thanks{$^{1}$ETH Z\"urich.}%
\thanks{$^{2}$VGG, University of Oxford.}%
\thanks{$^{*}$Corresponding author.}%
}

\begin{document}

\maketitle
\pagestyle{empty}

\begin{abstract}
Manipulating articulated objects requires identifying the relevant part and predicting how it can move.
We present \method, an instruction-conditioned model that grounds the task-relevant part from a single RGB image and predicts its 3D articulation affordance, including the mask, interaction point, motion type, axis, hinge, and motion extent.
These predictions directly define a 3D interaction trajectory.
To reduce reliance on limited 3D annotations, we bridge 2D human hand trajectories and 3D articulation through an analytic trajectory generator, allowing egocentric videos without 3D labels to supervise explicit articulation parameters.
The same formulation also supports joint training with 3D-labelled data, for which we derive a closed-form trajectory loss that requires neither explicit trajectory sampling nor annotated motion extent.
Trained jointly on SceneFun3D, HOI4D, EPIC-KITCHENS, and ARCTIC, \method improves axis and hinge estimation over prior image-based articulation methods while generalizing to object categories seen only in 2D human video.
\end{abstract}


\section{Introduction}
\label{sec:intro}

\begin{figure}[t]
  \centering
  \includegraphics[width=\columnwidth]{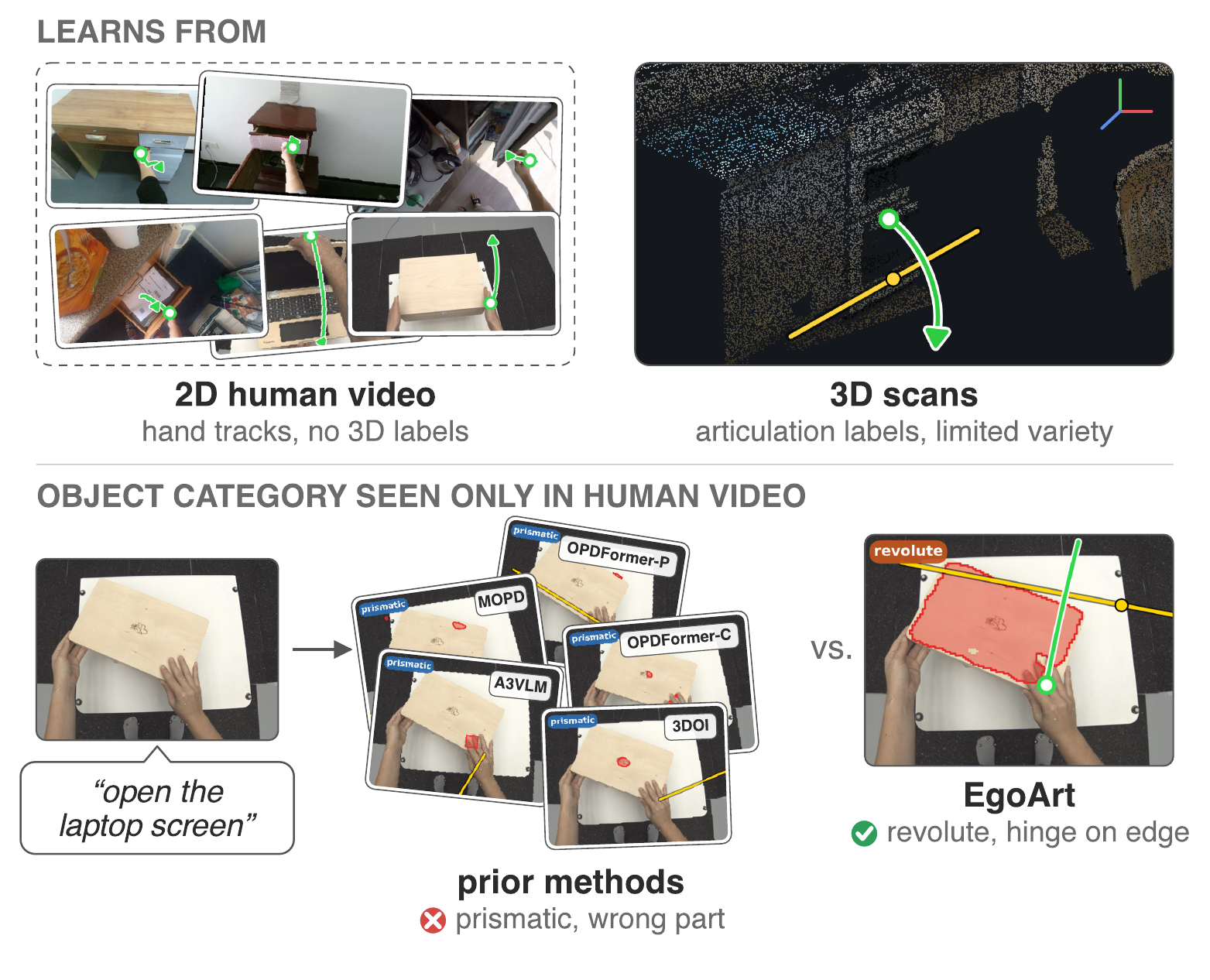}
  \caption{\method learns 3D articulation from 2D human video. Trained on hand trajectories (top left) and 3D articulation labels (top right), it recovers the hinge of a laptop lid, a category seen
    only in human video, while other 3D-supervised methods fail.}
  \label{fig:teaser}
\end{figure}



Understanding 3D articulation is fundamental to reasoning about the functionality of objects. 
Articulation describes how an object part can move, including its motion type, axis, hinge, and extent~\cite{li2020ancsh,jain2021screwnet}. 
These parameters capture the geometric constraints of object interaction and allow a robot to reason about action consequences. 
This understanding is essential for planning and manipulating across different interaction points, directions, and motion extents~\cite{mo2021where2act,eisner2022flowbot3d,yu2024gamma}.

Learning 3D articulation, however, remains limited by the availability of real-world 3D annotations. 
Existing approaches typically rely on point clouds~\cite{wang2019shape2motion,li2020ancsh,jiang2022ditto}, RGB-D scans~\cite{halacheva2025articulate3d}, CAD models~\cite{xiang2020sapien}, or explicitly annotated 3D articulation parameters~\cite{jiang2022opd}. 
Such annotations are \textit{expensive} to acquire and cover only a limited range of scenes and object categories. 
Consequently, current articulation models are largely trained on relatively narrow distributions of 3D-labelled data~\cite{jiang2022opd,sun2024opdmulti,qian2023threedoi,huang2024a3vlm}, limiting their ability to \textit{generalize} to the diversity of objects encountered in daily life.

With the rapid development and growing adoption of egocentric view recording glasses, egocentric video provides a promising source of broader supervision. 
Egocentric datasets~\cite{damen2022epic100,grauman2022ego4d,liu2022hoi4d} capture people interacting with diverse objects at a scale that existing 3D functional annotations cannot match. 
However, they typically provide only RGB observations and 2D motion cues rather than explicit 3D articulation labels. 
Such 2D trajectories contain rich information about how an object moves~\cite{liu2022joint,bahl2023vrb}, but existing articulation models do not directly use them to supervise explicit 3D articulation parameters.
This raises the question we answer in this paper: \textit{how can 2D human interaction trajectories supervise a model that predicts 3D articulation?}

We address this challenge with \method, an instruction-conditioned model that identifies the task-relevant actionable part and predicts its complete 3D articulation affordance from a single RGB image. The predicted mask, interaction point, motion type, axis, hinge, and motion extent jointly define a 3D interaction trajectory for manipulating that part. This analytic connection allows both 3D articulation annotations and 2D hand trajectories from human video to supervise the same underlying articulation parameters.
As a result, human interaction videos can be used to train a 3D articulation model \textbf{without} requiring 3D articulation labels for those videos, allowing the model to learn from objects and interactions beyond those covered by existing 3D articulation datasets.


In summary, our contributions are:
\begin{itemize}
    \item We introduce \method, an instruction-conditioned model that grounds
    the task-relevant actionable part in a scene and predicts its complete
    3D articulation affordance from a single RGB image, including the part
    mask, interaction point, motion type, axis, hinge, and motion extent.
    These predictions directly define a 3D interaction trajectory for
    manipulating the selected part.

    \item We propose a unified supervision framework that connects 2D human
interaction trajectories and 3D articulation through an analytic
trajectory generator, enabling egocentric videos without 3D articulation
labels to supervise explicit 3D articulation parameters.

    \item We derive a closed-form 3D articulation loss that couples the axis,
hinge, and interaction point through their induced motion, improving
articulation accuracy over direct parameter supervision while requiring
neither trajectory sampling nor ground-truth motion extent.
\end{itemize}

\section{Related Work}
\label{sec:related}

\subsection{Articulation estimation}
Most methods estimate articulation from 3D input. 
Some works segment movable parts and predict
joint type, axis and origin from point clouds or depth~\cite{wang2019shape2motion,yan2019rpmnet,li2020ancsh,jain2021screwnet,jiang2022ditto},
trained on synthetic assets~\cite{xiang2020sapien,geng2023gapartnet}; recent datasets bring the labels to
real scans~\cite{mao2022multiscan,delitzas2024scenefun3d,halacheva2025articulate3d}, where per-point voting
averaged over a part mask is the strongest method~\cite{halacheva2025articulate3d}. 
A second line of work, driven
by manipulation, predicts how a part will move as a dense flow or affordance and recovers axis and
origin from it~\cite{mo2021where2act,eisner2022flowbot3d,yu2024gamma}, rendering the motion analytically from
the parameters, a design our decoder shares. Image-based estimation exists too. OPD and its successors
detect openable parts with type, axis and origin from RGB or
RGB-D~\cite{jiang2022opd,sun2024opdmulti,li2024mopd}, 3DOI predicts how a queried point moves~\cite{qian2023threedoi},
and A3VLM writes the articulation as text~\cite{huang2024a3vlm}; OPD and A3VLM are trained on 3D-labelled
data alone and are limited to what that annotation covers, and 3DOI on video frames annotated by hand
with a 2D axis line, so it learns from images of interaction but not from motion. 
AFUN~\cite{wang2026afun} converts human-video motion into pseudo-3D supervision using estimated depth and learns a 3D Bézier motion curve. In contrast, \method predicts explicit 3D articulation parameters and supervises them directly in 2D by projecting their induced trajectory onto the observed hand track. The resulting representation explicitly exposes the motion type, axis, hinge, and extent for downstream manipulation.

\subsection{Learning from human video}
Egocentric and hand-object datasets record how people move objects at a scale no 3D annotation reaches~\cite{wang2023holoassist, kwon2021h2o,darkhalil2022visor,liu2022hoi4d,fan2023arctic,yoon2026egoxtreme}. 
Prior work mines them for 2D affordances: where a hand will touch and how it will move~\cite{nagarajan2019hotspots,liu2020fhoi,bahl2023vrb}, or point tracks that serve as targets for manipulation policies~\cite{wen2024atm,bharadhwaj2024track2act,yuan2024generalflow}.
FunRec~\cite{delitzas2026funrec} recovers explicit articulation from egocentric RGB-D video by fitting each sequence independently to 3D point tracks, without learning a predictive model. 
In contrast, \method turns 2D hand motion into supervision for a learned 3D articulation predictor, enabling scalable learning from human video and single-RGB-image inference at test time.

\subsection{Language-conditioned heads on frozen backbones}
Our model builds on referring segmentation, the task of producing the mask that a phrase refers to.
Prior work generally follows one of two designs: the text is fused into the image features and a decoder predicts the mask from the
fused features~\cite{wang2022cris}, or a general segmentation model is prompted with the phrase or with
points and boxes derived from it~\cite{kirillov2023sam}. Recent methods keep the image backbone frozen
and self-supervised~\cite{oquab2024dinov2,simeoni2025dinov3}: its features are strong and dense enough
that a light adapter reading them at several scales~\cite{ranftl2021dpt,chen2023vitadapter} suffices
for pixel-level tasks, and a text encoder trained to match the same feature space~\cite{jose2025dinotxt}
lets a phrase select image regions without retraining the backbone. This has been used to ground
affordances by name in open-vocabulary settings~\cite{li2024ooal}. 
We adopt a frozen DINOv3 backbone with its matched text encoder and replace the segmentation head with articulation prediction heads; our contribution lies in the heads and their supervision rather than the backbone.



\section{Method}
\label{sec:method}

\subsection{Task Definition}
\label{sec:task}
Given an RGB image $\mathbf{I}$, an instruction $\mathbf{T}$ specifying a part and an action (\eg ``open the left door of the closet''), and the
intrinsics $\mathbf{K}$, the model predicts the articulation affordance
tuple
\begin{equation}
  \big(M,\; \mathbf{p},\; c,\; \axis,\; \origin,\; \sweep\big),
  \label{eq:tuple}
\end{equation}
\ie the mask $M$ of the actionable
part, the interaction point $\mathbf{p}$, the motion type
$c \in \{\text{rot}, \text{trans}\}$, the unit axis $\axis$, a point $\origin$ on the axis (the hinge; unused
for prismatic parts) and the sweep $\sweep$, the arc length the interaction point travels. $M$ and
$\mathbf{p}$ are predicted in the image; $\mathbf{p}$ and $\origin$ are lifted to the camera frame with
predicted depths $z_p$, $z_q$ and $\mathbf{K}$. 
Human videos, which lack 3D articulation labels, supervise the model only through 2D hand motion.
For 2D supervision, we express trajectory displacements in units of the predicted interaction-point
depth $z_p$ (\cref{eq:loss2d}). Human video does not determine absolute metric scale;
3D-labelled sources provide metric supervision for the shared model.


\begin{figure*}[t]
  \centering
  \includegraphics[width=\textwidth]{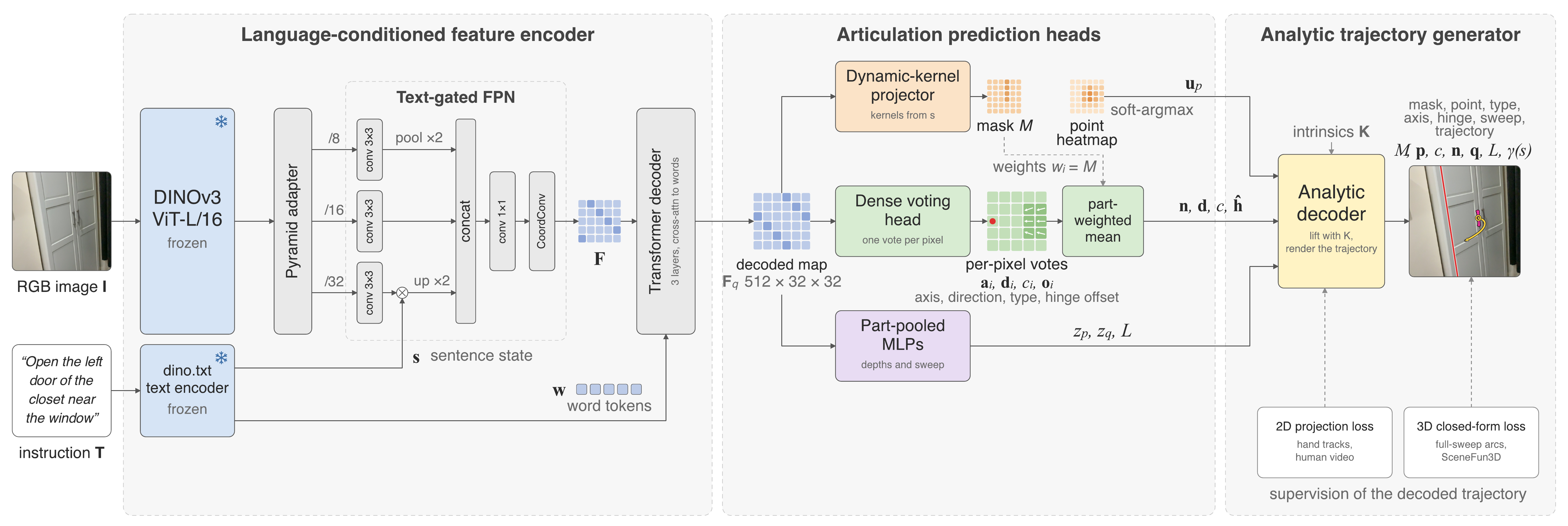}
  \caption{Overview of \method. 
  A language-conditioned encoder produces a feature map, from which articulation prediction heads estimate the part mask, interaction point, motion type, axis, hinge, and motion extent. An analytic decoder renders the corresponding interaction trajectory, enabling supervision from both 2D human hand tracks and 3D articulation annotations.
    }
  \label{fig:method}
\end{figure*}

\subsection{Language-Conditioned Feature Encoder}

The language-conditioned feature encoder takes an RGB image $\mathbf{I} \in \mathbb{R}^{3 \times H \times W}$ and an instruction
$\mathbf{T}$ as inputs and transforms them into a single language-conditioned feature map.
Following the CRIS layout~\cite{wang2022cris}, we replace the CLIP pair with a frozen DINOv3 and its matched text encoder. The encoder comprises a frozen vision-language encoder, a pyramid adapter, a text-gated feature pyramid, and a transformer decoder.

\noindent \textbf{Frozen encoder.} Images are encoded by DINOv3 ViT-L/16~\cite{simeoni2025dinov3}, while
instructions are encoded by the text encoder~\cite{jose2025dinotxt}, with the resulting visual and textual representations aligned in a shared 2048-dimensional embedding space.
Both encoders are frozen; all subsequent modules are trained from scratch.
The text encoder provides a sequence of projected text tokens $\mathbf{w} \in \mathbb{R}^{L \times 2048}$ and a global sentence
representation $\mathbf{s} \in \mathbb{R}^{2048}$.
Images are resized to $512 \times 512$, yielding a $32 \times 32$ grid
of visual patch tokens.


\noindent \textbf{Pyramid adapter.}
DINOv3 produces a feature map at stride 16.
Following the feature pyramid of ViTDet~\cite{li2022vitdet},
we derive three feature levels from the final ViT features:
a transposed convolution upsamples them to stride 8,
a $1\times1$ projection preserves stride 16,
and a strided convolution downsamples them to stride 32.
The resulting feature maps have 512, 1024, and 1024 channels, respectively.

\noindent \textbf{Text-gated feature pyramid.} 
The three pyramid levels are projected with $3\times3$ convolutions and aligned to stride 16.
The coarsest level is gated by the projected sentence representation $\mathbf{s}$, after which all levels are concatenated and fused by a $1\times1$ convolution and CoordConv to produce
$\mathbf{F}\in\mathbb{R}^{512\times32\times32}$.



\noindent \textbf{Transformer decoder.}
The fused feature map is flattened into $1024$ visual tokens and processed by three transformer layers.
Each layer applies self-attention over the visual tokens, followed by cross-attention to the projected text tokens.
We use 8 attention heads, a hidden dimension of 512, a feed-forward dimension of 1024, and sinusoidal positional encodings for both modalities.
The output tokens are reshaped into the decoded feature map $\mathbf{F}_q \in \mathbb{R}^{512 \times 32 \times 32}$, which is conditioned on the instruction and serves as the shared representation for all subsequent prediction heads.

\subsection{Articulation Prediction Heads}
\label{sec:articulation_heads}

The decoded feature map $\mathbf{F}_q$ is processed by three prediction heads
(\cref{fig:method}, middle): a dynamic-kernel projector, a dense voting head,
and part-pooled MLPs.

\noindent\textbf{Dynamic-kernel projector.}
The decoded map is upsampled to stride 4, while the sentence representation
$\mathbf{s}$ generates $3\times3$ convolutional kernels and biases.
Applying these instruction-conditioned kernels produces the part mask $M$
and an interaction-point heatmap at $128\times128$, together with an auxiliary
hinge heatmap used only during training.
A soft-argmax gives the 2D interaction point
$\mathbf{u}_p\in[0,1]^2$.

\noindent\textbf{Dense voting head.}
A convolutional head predicts at each spatial location $i$ of $\mathbf{F}_q$,
with normalized image coordinate $\mathbf{u}_i$,
an axis direction $\mathbf{a}_i$, a prismatic direction $\mathbf{d}_i$,
motion-type logits $\mathbf{c}_i$, and a 2D offset $\mathbf{o}_i$
from $\mathbf{u}_i$ to the projected hinge.
These votes are aggregated using the part mask as weights; for the hinge,
\begin{equation}
  \hat{\mathbf{h}} =
  \frac{\sum_i w_i(\mathbf{u}_i+\mathbf{o}_i)}
       {\sum_i w_i},
\end{equation}
where $w_i$ is the ground-truth mask during training and the predicted mask at test time; axis, direction, and motion type are aggregated analogously.

\noindent\textbf{Part-pooled MLPs.}
Small MLPs predict the interaction-point depth $z_p$, hinge depth $z_q$,
and sweep $\sweep$ from part-pooled features together with global image and
sentence features.
The predicted 2D interaction point $\mathbf{u}_p$ and hinge
$\hat{\mathbf{h}}$ are then lifted using $\mathbf{K}$ and their depths to
obtain the 3D points $\mathbf{p}$ and $\origin$.

\subsection{Analytic Trajectory Generation and Supervision}
\label{sec:trajectory}

\noindent\textbf{Analytic trajectory decoder.}
Within the trajectory generator, we construct the interaction trajectory analytically from the predicted articulation parameters:
\begin{equation}
  \gamma(s) =
  \begin{cases}
    \mathbf{p} + (\cos s\theta - 1)\mathbf{r}
    + \sin s\theta(\axis \times \mathbf{r}) & \text{rot},\\
    \mathbf{p} + s\,\sweep\,\mathbf{d} & \text{trans},
  \end{cases}
  \label{eq:decoder}
\end{equation}
where
$\mathbf{r}=(\mathbf{I}-\axis\axis^\top)(\mathbf{p}-\origin)$,
$\theta=\min(\sweep/\|\mathbf{r}\|,\pi)$, and $s\in[0,1]$.
The ground-truth motion type selects the branch during training and the
predicted type at test time.
Thus, $\gamma$ provides a differentiable mapping from the predicted
articulation parameters to their induced motion.

\noindent\textbf{2D hand-track supervision.}
Human videos provide 2D hand trajectories but no 3D articulation labels.
We express the decoded displacement in units of the predicted interaction-point depth:
\begin{equation}
  \Delta\bar\gamma(s)=\frac{\gamma(s)-\mathbf{p}}{z_p},
  \qquad z_p>0.
\end{equation}
For an observed hand track $\mathbf{x}_0,\ldots,\mathbf{x}_N$ in image coordinates,
we back-project its first position at unit depth, add this normalized displacement,
and reproject it using the camera intrinsics:
\begin{equation}
  \mathcal{L}_{2D} =
  \frac{\sum_k\left\|
    \pi_{\mathbf{K}}\!\left(
      \mathbf{K}^{-1}[\mathbf{x}_0^\top,1]^\top
      +\Delta\bar\gamma(s_k)
    \right)-\mathbf{x}_k
  \right\|^2}
  {\sum_k\|\mathbf{x}_k-\mathbf{x}_0\|^2+\epsilon}.
  \label{eq:loss2d}
\end{equation}
Here $\pi_{\mathbf{K}}$ denotes perspective projection with intrinsics $\mathbf{K}$
in the same image coordinate system as the track, and $\epsilon>0$ stabilizes the
denominator for short tracks. Under a common rescaling of $\mathbf{p}$, $\origin$,
$\sweep$, and $z_p$, the normalized displacement remains unchanged. This objective
therefore supervises articulation without recovering absolute metric scale.
We assume that the tracked hand point follows the actionable part during the
selected interaction segment.
Motion type, mask, and interaction point are additionally supervised with
cross-entropy, Dice/BCE, and heatmap losses.

\noindent\textbf{3D articulation supervision.}
For 3D-labelled data, the axis and hinge are available but the motion extent is not.
We use $(\cdot)^{*}$ to denote quantities induced by the ground-truth
articulation parameters.
We therefore integrate trajectory error over a full rotation, avoiding
an annotated or arbitrarily chosen sweep.
For revolute joints, let
$\mathbf r=(I-\mathbf n\mathbf n^\top)(\mathbf p-\mathbf q)$
and $\mathbf t=\mathbf n\times\mathbf r$.
Parameterizing the relative trajectory by rotation angle $\phi$,
\[
\int_0^{2\pi}
\|\Delta\gamma(\phi)-\Delta\gamma^*(\phi)\|^2 d\phi
=
\pi\left(3\|\Delta\mathbf r\|^2+\|\Delta\mathbf t\|^2\right),
\]
and normalizing by the ground-truth trajectory energy gives
\begin{equation}
\mathcal L_{\mathrm{3D}} =
\frac{3\|\Delta\mathbf r\|^2+\|\Delta\mathbf t\|^2}
     {4\|\mathbf r^*\|^2}
+\lambda(1-\axis^\top\axis^*),
\label{eq:loss3d}
\end{equation}
where $\Delta\mathbf r=\mathbf r-\mathbf r^*$ and
$\Delta\mathbf t=\mathbf t-\mathbf t^*$.
For prismatic joints, the trajectory term reduces to
$\|\mathbf d-\mathbf d^*\|^2$.
The axis term resolves sign ambiguity, while the 3D interaction point and
hinge are supervised with squared errors.

\noindent\textbf{Joint training.}
We jointly train a single model on \sfd and the three human-video datasets
(\hoi, \epic, \arctic).
Each mini-batch comes from one source and uses its available supervision:
the full 3D objective for \sfd, and the 2D projection, type, mask, and
heatmap losses for human video.
All sources share the same model parameters.
To balance the smaller human-video datasets, we sample them ten times per
epoch with augmentation.
\section{Experiments}
\label{sec:experiments}
\subsection{Implementation Details}
\label{sec:impl}

\noindent\textbf{Datasets.}
\sfd~\cite{delitzas2024scenefun3d} provides task descriptions, motion types,
and 3D articulation axes and origins in registered RGB-D scans.
We convert it to image-level records with an instruction, part mask,
interaction point, and articulation parameters in the camera frame.
After filtering invalid, small, border-clipped, and revolute elements with
lever radius below 10\,cm, we obtain 59,174 frames from 224 scenes,
22.5\,\% of which are revolute.

For 2D supervision, we construct records from
\hoi~\cite{liu2022hoi4d}, \epic~\cite{damen2022epic100}, and
\arctic~\cite{fan2023arctic}, containing an initial frame, actionable-part
mask, instruction, motion type, and hand trajectory estimated by
WiLoR~\cite{potamias2025wilor}.
Camera motion is compensated using ground-truth poses when available and
homographies otherwise; we use the first hand position as the interaction point and the remaining trajectory as 2D motion supervision.
For \hoi, motion types are derived from category and action;
for \epic, VISOR masks~\cite{darkhalil2022visor} are propagated with
SAM~2~\cite{ravi2025sam2} and motion types are inferred by a vision-language
model; for \arctic, we extract monotonic joint-motion segments and render
the actionable-part masks.
Its 3D articulation annotations are used only for evaluation.
\Cref{tab:data} summarizes the datasets.


\begin{table}[t]
  \centering
  \caption{Training data. Splits are by scene; 10\,\% of \sfd scenes and 15\,\% of each hand source
    form the test splits. Hand sources are repeated ten times per epoch with augmentation.}
  \label{tab:data}
  \footnotesize
  \setlength{\tabcolsep}{2.4pt}
  \begin{tabular*}{\columnwidth}{@{\extracolsep{\fill}}lrrlll@{}}
    \toprule
    Source & Train & Test & Part mask & Type & 3D axis \\
    \midrule
    \sfd    & 54,086 & 5,088 & scan splat  & annotated & train \\
    \hoi    &  2,383 &   438 & \hoi labels & rules     & none \\
    \epic   &    306 &    53 & VISOR+SAM~2 & VLM       & none \\
    \arctic &  2,230 &   329 & rendered    & CAD       & eval \\
    \bottomrule
  \end{tabular*}
\end{table}

\begin{table*}[t]
  \centering
  \caption{Results on the \sfd test split (best in bold, second best underlined). Detectors are retrained on our split, the OPD-based image methods at $512\times384$, USDNet at its 2\,cm voxels.
    $^{\dagger}$: oracle-matched instance (best IoU per element). $^{\ddagger}$: A3VLM's box hull (caps \pdet at 77.1).
    Rows given the ground-truth part location are upper bounds. $^{\S}$: 3DOI's axis is undirected, so
    these ignore the sign (23.2 \ma with it). 3DOI's axis column is unsigned.}
  \label{tab:main}
  \setlength{\tabcolsep}{3pt}
  \setlength{\aboverulesep}{0pt}\setlength{\belowrulesep}{0pt}   
  \renewcommand{\arraystretch}{1.12}
  \footnotesize
  \begin{tabularx}{\textwidth}{@{}ll*{2}{>{\centering\arraybackslash}X}|*{2}{>{\centering\arraybackslash}X}|*{5}{>{\centering\arraybackslash}X}}
    \toprule
    Method & Input & \ma$\uparrow$ & MAO$\uparrow$ & axis$\downarrow$ & origin$\downarrow$ & \miou$\uparrow$ & \pdet$\uparrow$ & $+$M$\uparrow$ & $+$MA$\uparrow$ & $+$MAO$\uparrow$ \\
    \midrule
    OPDFormer-C~\cite{sun2024opdmulti} & RGB-D      & 26.0 & 21.6 & 28.2 & 0.370 & 0.340$^{\dagger}$ & 57.5$^{\dagger}$ & 53.8 & 22.8 & 19.2 \\
    OPDFormer-P~\cite{sun2024opdmulti} & RGB        & 14.4 & 9.4 & 41.4 & 0.725 & 0.372$^{\dagger}$ & 63.7$^{\dagger}$ & 60.4 & 13.1 & 8.6 \\
    MOPD~\cite{li2024mopd}             & RGB        & 17.2 & 11.6 & 42.1 & 0.666 & 0.357$^{\dagger}$ & 61.4$^{\dagger}$ & 56.5 & 14.9 & 10.3 \\
    USDNet~\cite{halacheva2025articulate3d} & scan  & 21.8 & 18.0 & \best{16.3} & 0.988 & 0.071$^{\dagger}$ & 5.4$^{\dagger}$ & 5.4 & 3.4 & 2.5 \\
    \midrule
    A3VLM~\cite{huang2024a3vlm}        & RGB+text   & \second{43.8} & 35.5 & 21.5 & 0.434 & \second{0.240}$^{\ddagger}$ & \second{46.9}$^{\ddagger}$ & \second{45.5} & \second{22.6} & \second{20.3} \\
    \midrule
    \multicolumn{4}{@{}l|}{\textit{Given the ground-truth part location}} & \multicolumn{2}{c|}{} & \multicolumn{5}{c}{\cellcolor{gray!15}\textit{not comparable: the part location is an input}} \\
    A3VLM~\cite{huang2024a3vlm}        & RGB+GT box & \best{45.7} & \best{39.1} & 26.6 & \second{0.361} & \cellcolor{gray!15}0.408$^{\ddagger}$ & \cellcolor{gray!15}77.1$^{\ddagger}$ & \cellcolor{gray!15}74.2 & \cellcolor{gray!15}35.3 & \cellcolor{gray!15}32.1 \\
    3DOI~\cite{qian2023threedoi}       & RGB-D+GT pt & 35.7$^{\S}$ & 33.1$^{\S}$ & 30.5$^{\S}$ & 0.811 & \cellcolor{gray!15}0.595 & \cellcolor{gray!15}96.2 & \cellcolor{gray!15}81.1 & \cellcolor{gray!15}33.5$^{\S}$ & \cellcolor{gray!15}31.0$^{\S}$ \\
    \midrule
    \textbf{\method (ours)} & RGB+text & 42.7 & \second{35.9} & \second{16.5} & \best{0.248} & \best{0.277} & \best{51.9} & \best{49.9} & \best{29.1} & \best{24.8} \\
    \bottomrule
  \end{tabularx}
\end{table*}

\begin{figure}[t]
  \centering
  \setlength{\tabcolsep}{0pt}
  \begin{minipage}[t]{0.3514\columnwidth}\centering
    \includegraphics[width=\linewidth]{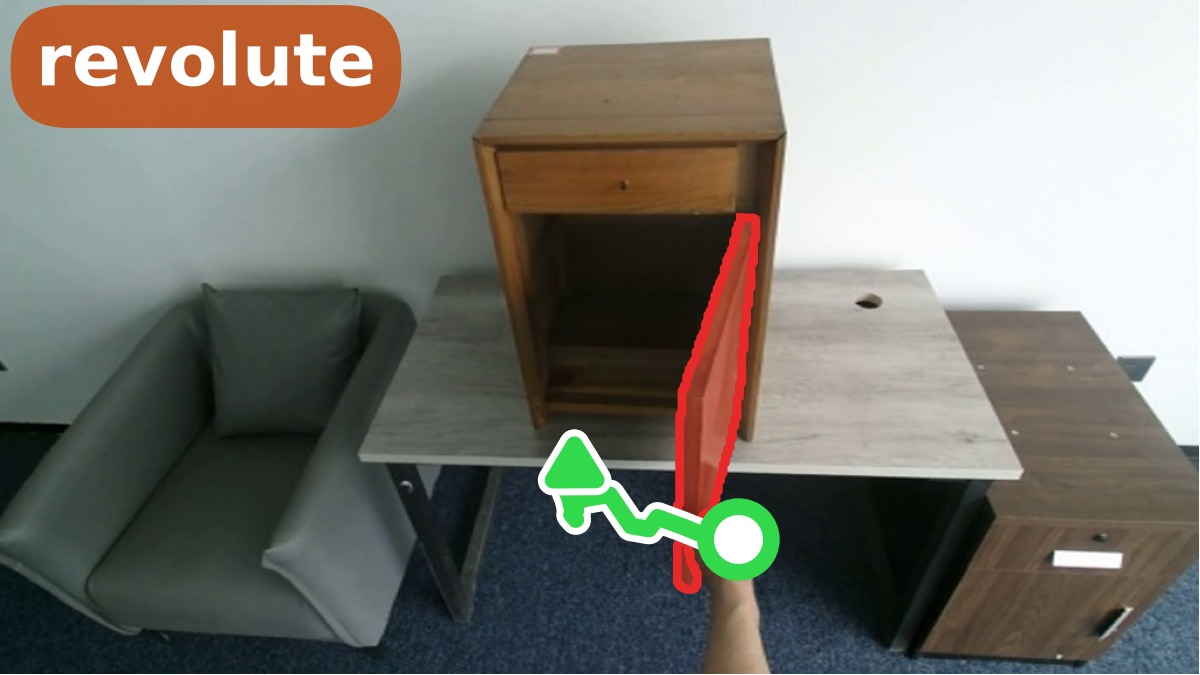}\\[1pt]
    {\scriptsize \textbf{\hoi}\\ \textit{``Close the lower cabinet door''}}
  \end{minipage}\hfill%
  \begin{minipage}[t]{0.3514\columnwidth}\centering
    \includegraphics[width=\linewidth]{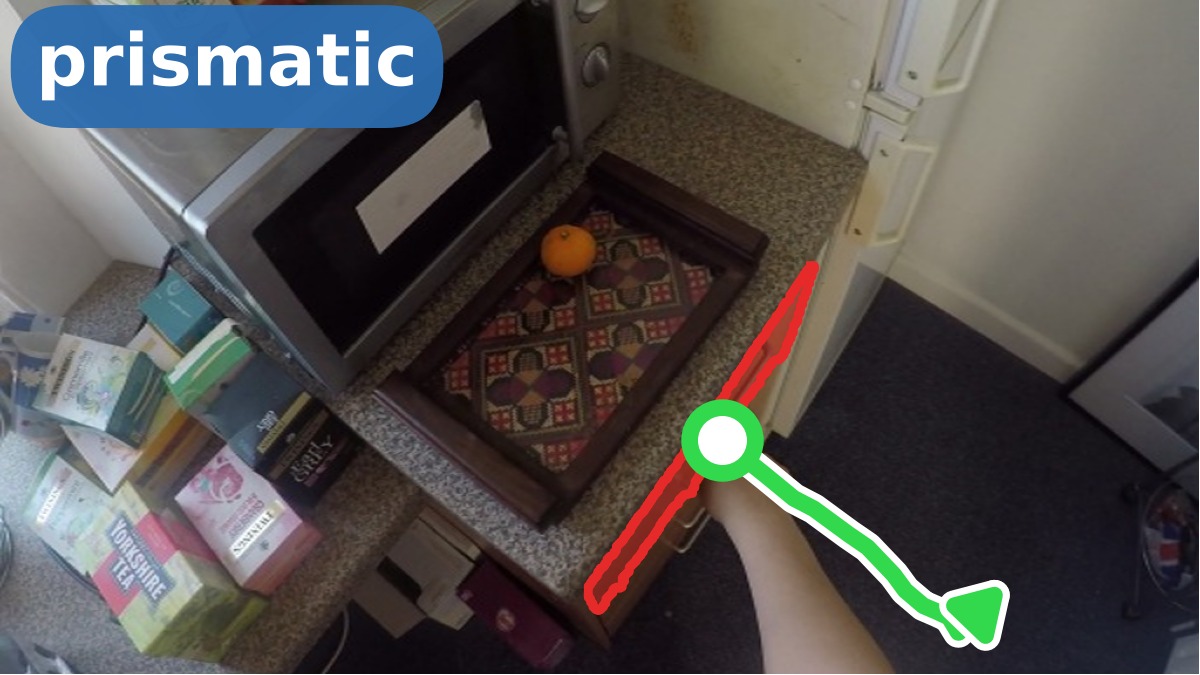}\\[1pt]
    {\scriptsize \textbf{\epic}\\ \textit{``Open drawer''}}
  \end{minipage}\hfill%
  \begin{minipage}[t]{0.2771\columnwidth}\centering
    \includegraphics[width=\linewidth]{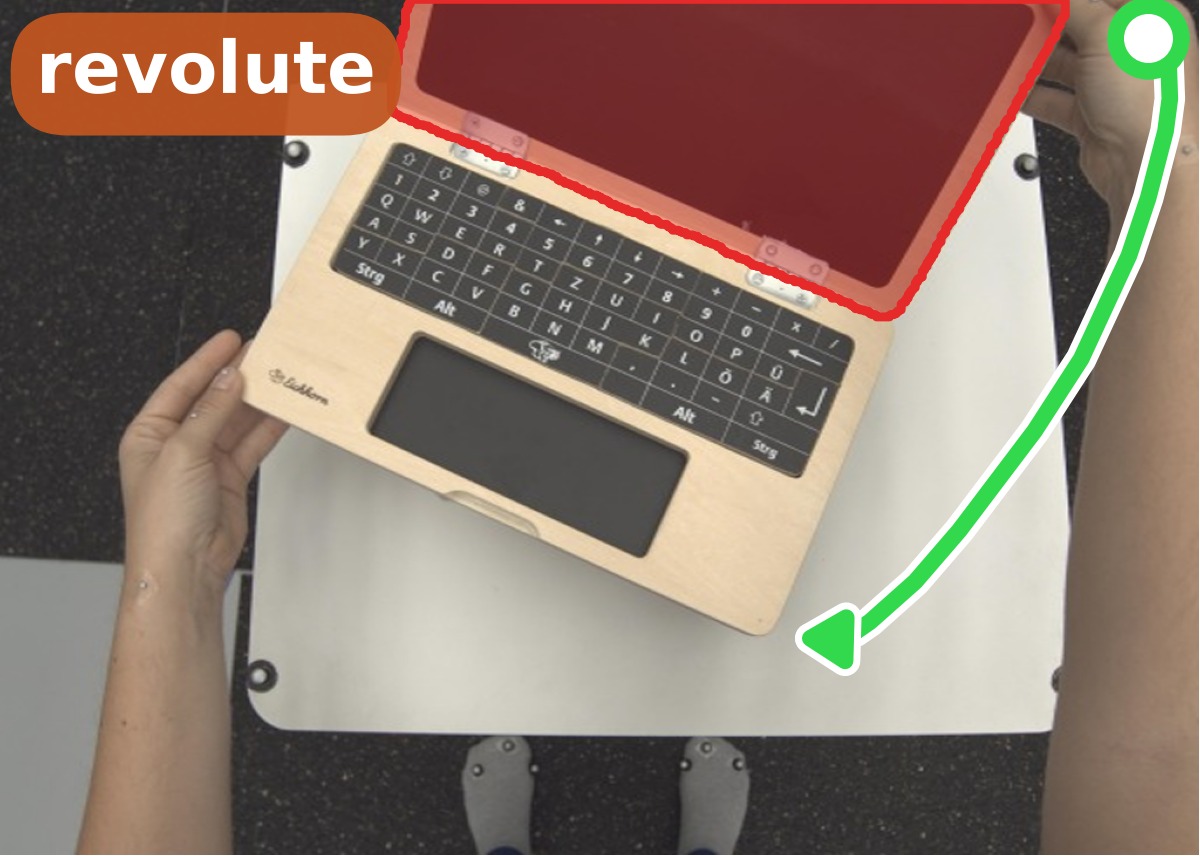}\\[1pt]
    {\scriptsize \textbf{\arctic}\\ \textit{``Close the laptop screen''}}
  \end{minipage}
  \caption{Records mined from the three human-video sources. Each record is a frame with the mask of
    the actionable part (red), the track of the acting hand's knuckle over the interaction (green; ring at
    the interaction point, arrowhead at the end), a motion-type label and an instruction.}
  \label{fig:data}
\end{figure}

\noindent\textbf{Evaluation.}
On \sfd, each test frame has one annotated element with type, axis $\axis^{\ast}$ and hinge line, and
each method makes one prediction per frame. \emph{Axis} is the signed angle between the predicted
direction (rotation axis or direction of travel, by predicted type) and $\axis^{\ast}$, over detected
frames; \emph{origin} is the distance from the predicted hinge to $\origin^{\ast}$, the point of the
annotated axis nearest the interaction point, over revolute frames with a hinge prediction. \miou is
the mean mask IoU and \pdet the fraction of frames with IoU $\geq 0.25$. \ma is the fraction of frames
with the correct type and the axis within $10^{\circ}$ (sign included); MAO also requires the hinge
within 10\,cm of the annotated axis line on revolute frames. $+$M, $+$MA and $+$MAO are the same tests
counted on detected frames only, as in OPD, whose IoU 0.5 and 25\,cm thresholds we adapt to
handle-sized elements. Detectors are scored on their instance that best overlaps the element and 3DOI
is given the interaction point, which favours the baselines.

On human video, masks are scored by \miou, and the axis by the unsigned angle to a 3D ground truth
the model never saw: the part poses of \hoi (325 articulated records), the CAD axes of \arctic and
our own annotations on the 53 \epic test records; the sources define no opening direction, so the sign
is not scored, chance is $57.3^{\circ}$, and \ma uses a $30^{\circ}$ tolerance on the unsigned angle. \emph{Contact} is the image distance (fraction of the
image) between the predicted interaction point and the hand's first position; \emph{endpoint} is the same distance between the end of the decoded
trajectory, projected with the model's own depth, and the end of the hand track, a scale-free test of
extent, direction and shape. Hinges are not scored on video, where metric depth is unsupervised.

\noindent\textbf{Training.}
Our model has 939M parameters, of which 72M are trainable; the DINOv3
vision and text encoders remain frozen.
We train with Adam for 20 epochs using batch size 64, learning rate
$2\times10^{-5}$, weight decay $10^{-4}$, and mixed precision.
The learning rate is reduced by $10\times$ after epochs 16 and 19.
Training takes about 5\,h on one RTX PRO 6000.


\subsection{Results on \sfd}
\label{sec:main}

\begin{figure*}[t]
  \centering
  \includegraphics[width=\textwidth]{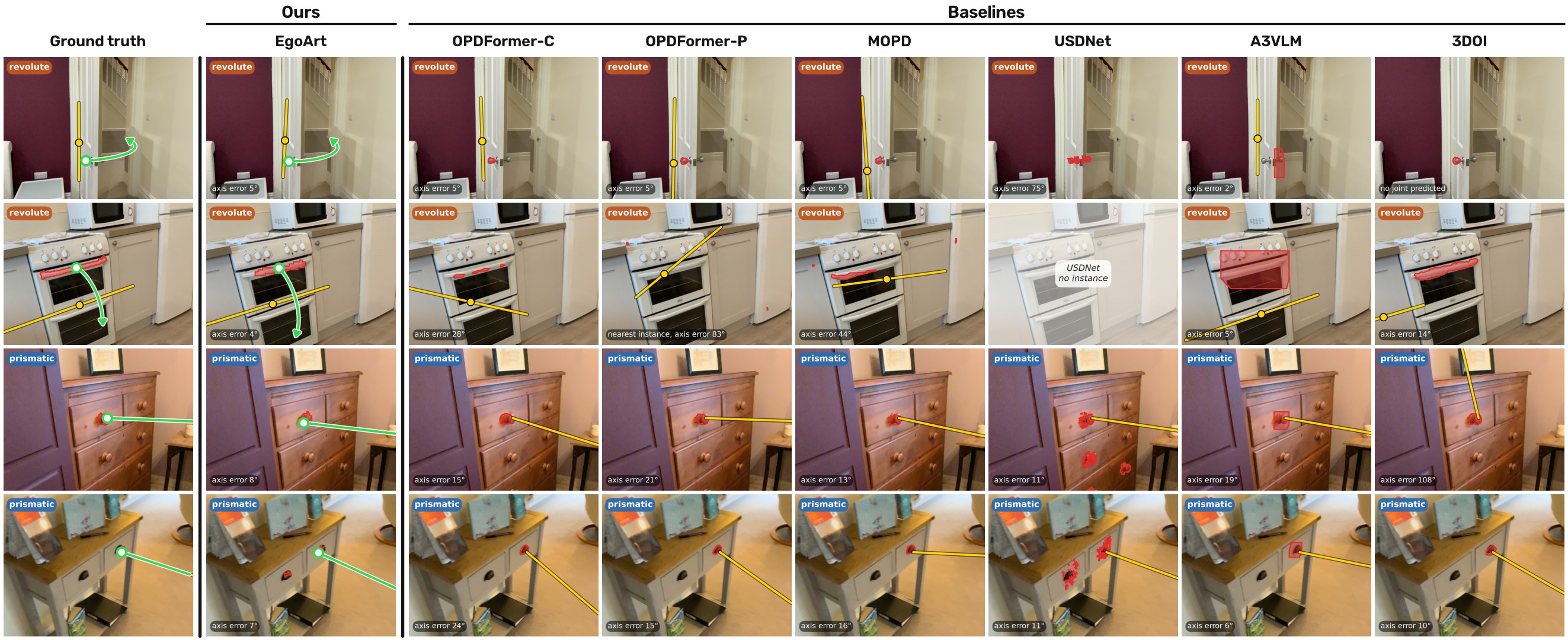}
  \caption{
\sfd test frames, one per row.
Red: predicted part; yellow: axis, drawn as the hinge line with its foot for revolute parts and as the direction of travel for prismatic ones; green: motion of the interaction point (white) over the annotated extent.
Green trajectories are shown only for the ground truth and EgoArt, since the compared baselines do not predict interaction points; 3DOI instead takes an interaction point as input.
None of the compared baselines predicts motion extent, which EgoArt additionally estimates.
Detectors show their oracle-matched instance (the nearest detection if none overlaps), and A3VLM its box hull.
}
  \label{fig:main_qual}
\end{figure*}

\cref{tab:main} compares \method with prior articulation estimators retrained on \sfd. 
The previous methods were designed for parts, not functional elements: a \sfd handle is about 12 pixels wide at OPDFormer's 256 by 192 input.
To make the comparison fair while preserving the $4{:}3$ input aspect ratio assumed by the OPD-based architectures, we retrain them at $512\times384$, keeping all other settings unchanged; EgoArt uses $512\times512$ inputs.
OPDFormer-C, which regresses the axis in the camera frame, is the
best of them; OPDFormer-P, whose axis comes from a predicted object pose, and MOPD, which adds an
object-level branch to it, land at 14.4 and 17.2 \ma with origins 0.7\,m off. USDNet has the best axis in the table, 16.3 degrees, but on the 5\% of frames in which it finds the element at all: these are the large elements whose scan geometry fixes the axis, and its ungated MA of 21.8 shows what happens on the rest. Halving its voxels to 1 cm finds four times as many elements and raises its axis error to 42 degrees, so the number reflects which frames it answers, not a better axis estimator. 

The
strongest prior method is A3VLM, a 13B vision-language model retrained on \sfd:
given our instruction it reaches 43.8 \ma, one point above \method, but its axes are
$5^{\circ}$ less accurate, its origin 19\,cm further off, and it localises the part far less often
(\pdet 46.9 against a 77.1 ceiling for its box output), at roughly 180 times the trainable parameters.
Handing it the ground-truth box lifts its \ma only to 45.7, 
suggesting that grounding is not its primary bottleneck.
The detectors'
mask and \pdet numbers are oracle-matched and not comparable to ours: the oracle hands each detector
the ground-truth element and its best-overlapping instance at any confidence, two things a
text-grounded model has to get right itself (with a confidence threshold of 0.5 the image detectors'
\pdet falls to 5.4 to 7.1). Even with that head start, which puts the image detectors above us on \miou
and \pdet, \method is ahead on every articulation column: its gated axis and hinge rates are six and
five points above the best detector's, its ungated \ma 17 points above, its axis error $12^{\circ}$
lower and its origin 12\,cm closer. A3VLM is the only baseline that, like ours, takes the
instruction; 3DOI is prompted with the ground-truth interaction point, which gives it the best masks of
any baseline but only 35.7 \ma even with its axis sign ignored: it answers ``free-form'' for a fifth of the elements and finds fewer than
half of the hinges. \Cref{fig:main_qual} shows the same comparison on test frames. With the oracle the detectors find the
handle, but their axes are tilted across the oven door and off the drawers' travel; A3VLM's axes are
close but its part is a box; 3DOI segments the part but calls the door free-form and misdirects a
drawer; \method puts the hinge line on the door and oven seams and the travel along the drawers.

\subsection{Does human video help 3D articulation?}
\label{sec:2dhelps}
\begin{table*}[t]
  \centering
  \caption{Training with and without human video. Top: \sfd test split, protocol of \cref{tab:main}.
    Bottom: hand-video test records, zero-shot for the \sfd-only row; \ma with a $30^{\circ}$ tolerance
    ($^{*}$: our own EPIC annotations, 53 records, indicative only).}
  \label{tab:human}
  \setlength{\tabcolsep}{3pt}
  \scriptsize
  \begin{tabular*}{\textwidth}{@{\extracolsep{\fill}}lcc|cc|ccccc@{}}
    \toprule
    & \multicolumn{9}{c}{\sfd} \\
    \cmidrule(lr){2-10}
    Data & \ma$\uparrow$ & MAO$\uparrow$ & axis$\downarrow$ & origin$\downarrow$ & \miou$\uparrow$ & \pdet$\uparrow$ & $+$M$\uparrow$ & $+$MA$\uparrow$ & $+$MAO$\uparrow$ \\
    \midrule
    \sfd only     & \best{43.7} & 35.6 & 19.2 & 0.262 & 0.263 & 48.8 & 44.9 & 26.5 & 21.6 \\
    + human video & 42.7 & \best{35.9} & \best{16.5} & \best{0.248} & \best{0.277} & \best{51.9} & \best{49.9} & \best{29.1} & \best{24.8} \\
    \bottomrule
  \end{tabular*}
  \par\vspace{3pt}
  \setlength{\tabcolsep}{1.5pt}
  \begin{tabular*}{\textwidth}{@{\extracolsep{\fill}}lccccc|ccccc|ccccc@{}}
    \toprule
    & \multicolumn{5}{c|}{\hoi} & \multicolumn{5}{c|}{EPIC$^{*}$} & \multicolumn{5}{c}{\arctic} \\
    Data & \ma$\uparrow$ & axis$\downarrow$ & \miou$\uparrow$ & contact$\downarrow$ & endpoint$\downarrow$ & \ma$\uparrow$ & axis$\downarrow$ & \miou$\uparrow$ & contact$\downarrow$ & endpoint$\downarrow$ & \ma$\uparrow$ & axis$\downarrow$ & \miou$\uparrow$ & contact$\downarrow$ & endpoint$\downarrow$ \\
    \midrule
    \sfd only     & 20.3 & 53.4 & 0.01 & 0.217 & 0.361 & \best{56.6} & \best{35.7} & 0.01 & 0.203 & 0.356 & 11.6 & 56.6 & 0.03 & 0.213 & 0.391 \\
    + human video & \best{28.6} & \best{42.9} & \best{0.51} & \best{0.020} & \best{0.056} & 47.2 & 36.7 & \best{0.19} & \best{0.055} & \best{0.219} & \best{29.5} & \best{45.8} & \best{0.51} & \best{0.060} & \best{0.164} \\
    \bottomrule
  \end{tabular*}
\end{table*}

To isolate the contribution of human video, we retrain the final model
without the three hand-video sources and evaluate both models on \sfd and
on the hand-video test records, where the \sfd-only model is zero-shot
(\cref{tab:human}). On \sfd, joint training largely preserves performance: \ma and MAO stay
within one point (43.7 against 42.7, 35.6 against 35.9), the gated rates rise, and the axis and
origin errors improve from $19.2^\circ$ to $16.5^\circ$ and from 0.262\,m to
0.248\,m.

The effect is much larger on human-video data. On \hoi and \arctic the joint model passes the $30^\circ$ \ma test on 29 and 30\,\% of the records
against 20 and 12\,\% for the \sfd-only model, whose axes sit near chance ($53.4^\circ$ and
$56.6^\circ$ against $57.3^\circ$ for a random direction); the joint model brings them to
$42.9^\circ$ and $45.8^\circ$. The \sfd-only model does not find the parts
(0.01 mIoU on \hoi and \epic) and puts its interaction point a fifth of the image away from the
hand, while the joint model segments them (0.51 and 0.19 mIoU), places the contact point within 0.02
to 0.06 of the image of the hand, and ends its decoded motion within 0.06 to 0.22 of the image of where
the hand ended. Human video is what
makes the model work on objects that scanned 3D data does not cover.


\begin{figure*}[t]
  \centering
  \includegraphics[width=\textwidth]{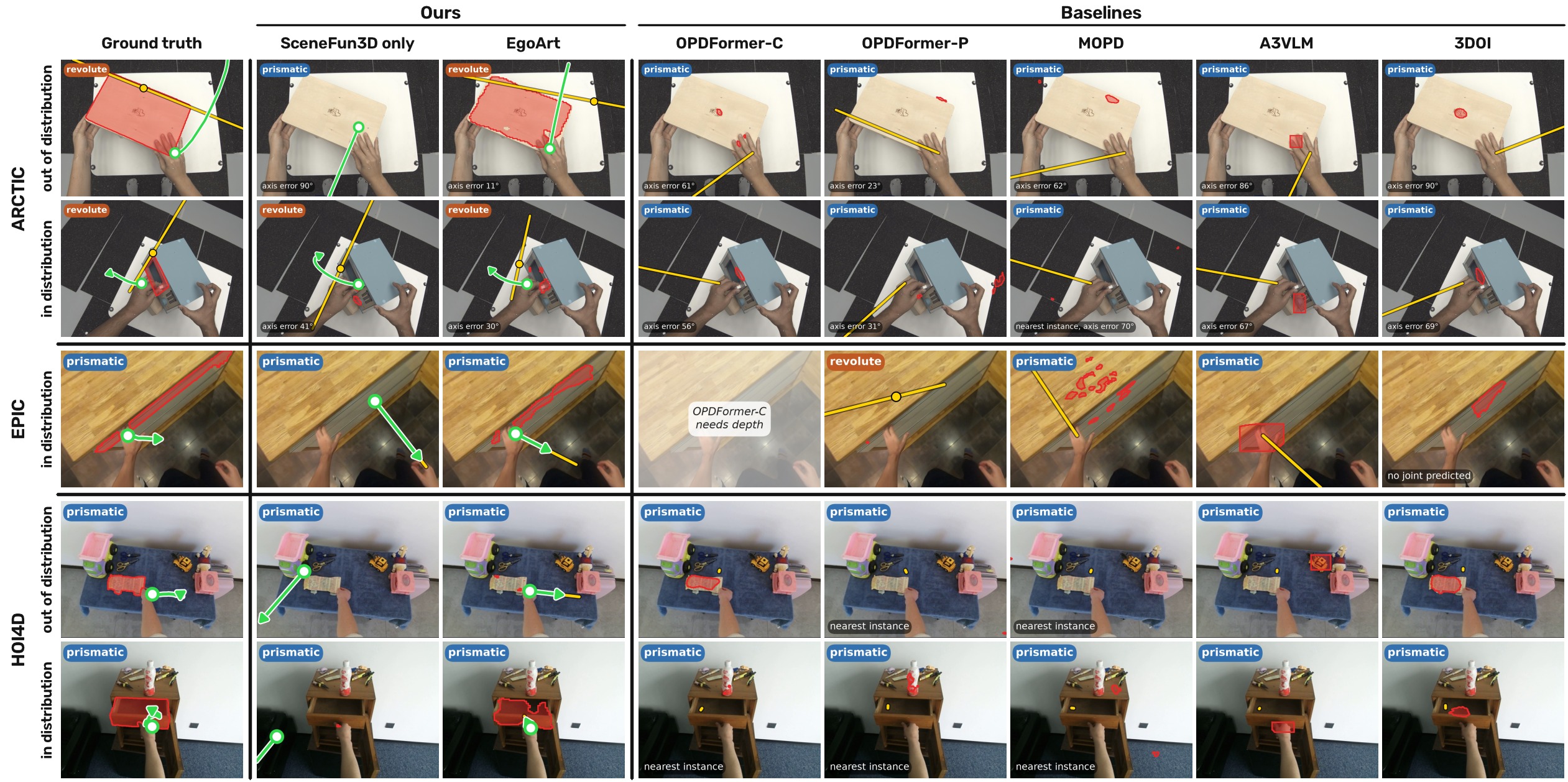}
  \caption{Hand-video test frames, grouped by source and marked in or out of distribution by whether
    \sfd contains the category. Overlays as in \cref{fig:main_qual}, with the hand track as ground-truth
    motion and \method's decoded trajectory as its own. OPDFormer-C needs depth, which \epic lacks;
    USDNet needs a scan and is omitted.}
    \vspace{-4mm}
  \label{fig:qual}
\end{figure*}

EPIC-KITCHENS has no official 3D articulation labels, so we manually
annotate axes for its 53 test records. Given this small evaluation set,
the differences between the two models are indicative only and we do
not draw conclusions from their ordering. On HOI4D and ARCTIC,  
the jointly trained model performs clearly better than chance, demonstrating that human-video supervision can transfer to 3D articulation.
The transfer is strongest for box lids and laptop
screens ($19^\circ$ mean axis error on each), whose longer motion arcs
constrain the axis more strongly, and weaker for small parts with short
trajectories such as scissors and espresso levers.

\cref{fig:qual} illustrates this transfer. On categories represented
in SceneFun3D, such as microwave doors and drawers, the SceneFun3D-only
model already degrades when moving from scanned scenes to human video.
The difference is clearer for categories absent from SceneFun3D, such as
a laptop lid and a toy car: the SceneFun3D-only model fails to recover
their actionable parts or motion, whereas the jointly trained model
segments the parts, predicts the correct motion type, and moves the
interaction point consistently with the observed hand trajectory.
These examples show how human-video supervision extends articulation
prediction beyond the object categories covered by 3D-labelled scans.

\begin{figure}[t]
  \centering
  \includegraphics[width=\columnwidth]{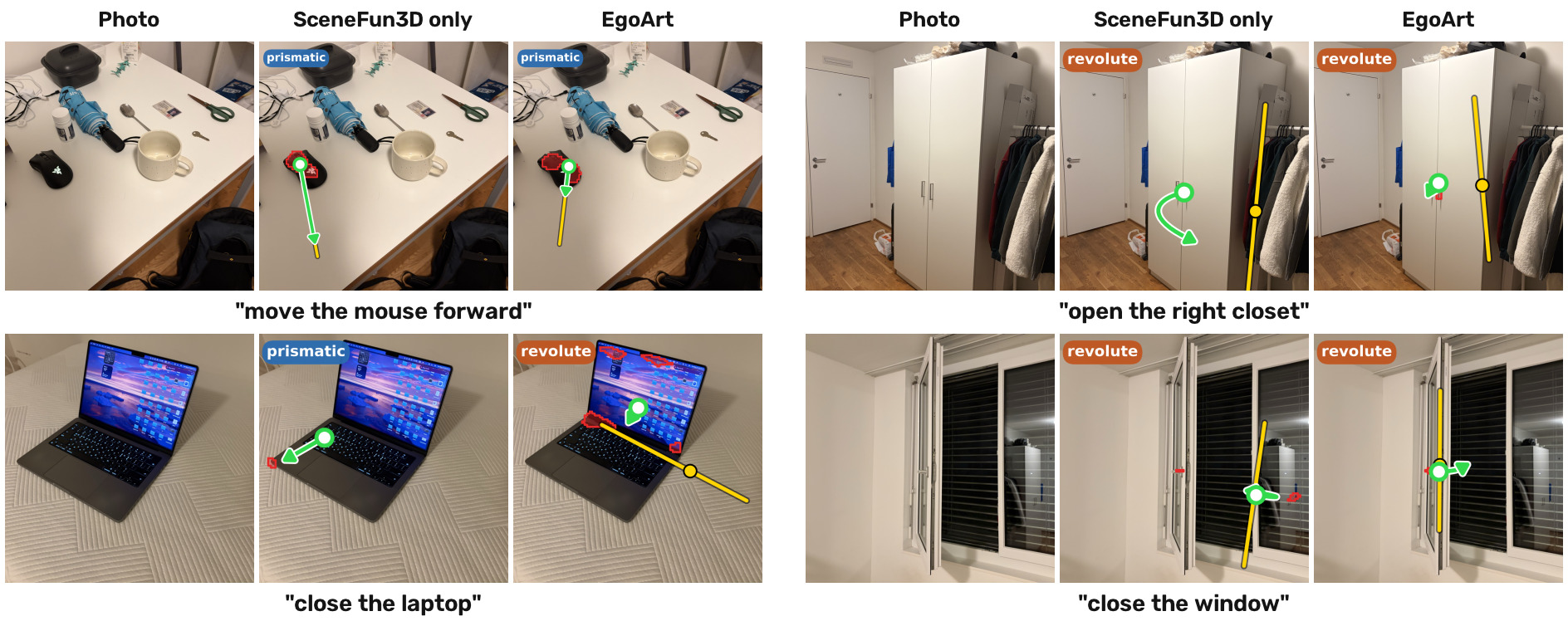}
  \caption{Phone photos outside every training set, with the \sfd-only model and \method. Both handle the
    room door, a category \sfd covers: handle found, revolute, a near-vertical hinge line, though inside
    the door rather than on its edge. On the laptop only \method finds the screen and calls it revolute;
    the \sfd-only model segments the external keyboard and predicts a slide.}
  \label{fig:wild}
\end{figure}

\subsection{In the wild Results}
\label{sec:wild}
Fig.~\ref{fig:wild} shows both models on phone photos from environments absent from both \sfd and the hand-video datasets. Both models generalize, to some extent, to objects absent from all training sources, such as the mouse, possibly aided by the pretrained vision-language backbone.
On the closet door, both models also succeed, consistent with doors and cabinets being well represented in \sfd, although \method predicts the articulation more precisely. The clearest difference appears on the laptop, a category absent from \sfd but present in human video: the \sfd-only model predicts prismatic motion on the keyboard, whereas \method identifies the screen, its hinge, and the correct revolute motion. This example highlights how human-video supervision extends articulation prediction to categories not covered by 3D training data.

\subsection{Ablation Study}
\label{sec:ablations}
\begin{table}[t]
  \centering
  \caption{Ablations on the \sfd test split. All rows use the final method and data; one factor changes
    per block.}
  \label{tab:ablation}
  \setlength{\tabcolsep}{4pt}
  \footnotesize
  \begin{tabular*}{\columnwidth}{@{\extracolsep{\fill}}lccccc@{}}
    \toprule
    Variant & \ma$\uparrow$ & MAO$\uparrow$ & axis$\downarrow$ & origin$\downarrow$ & \miou$\uparrow$ \\
    \midrule
    \multicolumn{6}{@{}l}{\textit{3D loss}} \\
    Direct parameter losses     & 36.7 & 28.5 & 20.1 & 0.305 & 0.270 \\
    Closed form (ours)          & \best{42.7} & \best{35.9} & \best{16.5} & \best{0.248} & \best{0.277} \\
    \midrule
    \multicolumn{6}{@{}l}{\textit{Articulation head}} \\
    Pooled MLP                  & 36.9 & 32.0 & 24.7 & 0.301 & 0.239 \\
    Attention pooling           & 32.4 & 27.2 & 24.4 & 0.345 & 0.273 \\
    Dense voting (ours)         & \best{42.7} & \best{35.9} & \best{16.5} & \best{0.248} & \best{0.277} \\
    \bottomrule
  \end{tabular*}
\end{table}

\noindent \textbf{The 3D loss.} 
We compare our closed-form 3D loss with direct supervision of the articulation parameters, keeping all other settings unchanged.
The direct baseline independently supervises the axis, hinge, and interaction point, whereas our loss couples them through the induced motion trajectory.
As shown in \Cref{tab:ablation} (top), our loss improves \ma from 36.7 to 42.7 and MAO from 28.5 to 35.9, while reducing the axis error by $4^{\circ}$ and the origin error by 6\,cm.
It also requires neither trajectory sampling nor annotated motion extent.

\noindent \textbf{The articulation head.} 
We compare several articulation head designs on the same decoded feature map, including pooled MLPs, attention-based pooling, and our dense voting head.
Pooling compresses the spatial features of the part into a global representation, whereas dense voting preserves spatial information by predicting per-pixel votes for the motion type, axis, and hinge offset.
As shown in \Cref{tab:ablation}, dense voting performs best across all metrics: 42.7 \ma and 35.9 MAO against 36.9 and 32.0 for the pooled head, with the origin error reduced to 0.248\,m.
The lower origin error suggests that spatial voting better preserves the local geometric evidence needed to locate the articulation axis.




\section{Future Work}
\label{sec:future_work}
Joint training with 3D articulation annotations reduces the geometric ambiguity of 2D hand trajectories and grounds predictions in physical geometry. Short trajectories and objects seen only through 2D supervision nevertheless remain challenging; additional geometric cues and uncertainty estimates could help constrain these predictions. Combining hand and object tracking could improve robustness to grasp changes, slippage, and occlusion, while better camera-motion compensation could reduce supervision noise. Another direction is to extend \method to interactions requiring a sequence of articulations, such as turning a door handle before rotating the door about its hinge. This would require identifying the relevant parts, predicting their individual motions, and reasoning about the order and dependencies between actions. Building on our real-world robot demonstrations, broader evaluation across objects, environments, and interaction conditions would help establish manipulation reliability.

\section{Conclusion}

We presented \method, an instruction-conditioned model that grounds the task-relevant part in a scene and predicts a complete 3D articulation affordance from a single RGB image. 
By analytically mapping the predicted articulation to an interaction trajectory, \method can learn jointly from 3D articulation annotations and 2D hand trajectories in human video. 
Our experiments show that human-video supervision, enabled by the hand-trajectory bridge, improves 3D axis prediction on human-video data and extends articulation prediction to object categories absent from the 3D training data, while preserving performance on the 3D benchmark.
These results show that human interaction video can serve as scalable supervision for 3D articulation, reducing reliance on annotated 3D scans.



\bibliographystyle{IEEEtran}
\bibliography{IEEEabrv,refs}

\end{document}